\documentclass[letterpaper,journal]{IEEEtran}
\usepackage{amsmath,amsfonts,amssymb}
\usepackage{algorithmic}
\usepackage{algorithm}
\usepackage{float}
\usepackage{array}
\usepackage[caption=false,font=normalsize,labelfont=sf,textfont=sf]{subfig}
\usepackage{textcomp}
\usepackage{url}
\usepackage{verbatim}
\usepackage{graphicx}
\graphicspath{{figures/}}
\usepackage{cite}
\usepackage{booktabs}
\usepackage{multirow}
\usepackage{xcolor}
\usepackage{placeins}

\usepackage[unicode,colorlinks=true,citecolor=green,linkcolor=red,urlcolor=blue]{hyperref}

\begin{document}

\raggedbottom

\title{Task-Importance-Guided Semantic Image\\Transmission for UAV Reconnaissance}

\author{Guang~Li,
        Yanbo~Li,
        Jianjun~Zhang,
        Yue~Cai,
        and~Zhongke~Gao,~\IEEEmembership{Senior Member,~IEEE}
\thanks{This work was supported by the China National New Generation Artificial Intelligence Innovation Program under Grant 25ZGZNGX00010 and the Tianjin Key Research and Development Program under Grant 25YFYFFG00630. \emph{(Corresponding author: Zhongke Gao.)}}%
\thanks{G.~Li and Z.~Gao are with the School of Electrical and Information Engineering, Tianjin University, Tianjin 300072, China (e-mail: smileangellg@tju.edu.cn; zhongkegao@tju.edu.cn). G.~Li is also with Tianjin 712 Communication \& Broadcasting Co., Ltd., Tianjin 300462, China.}%
\thanks{Y.~Li is with Tianjin Electronic Information College, Tianjin, China (e-mail: liyanbo@tju.edu.cn).}%
\thanks{J.~Zhang is with the Civil Aviation University of China, Tianjin, China (e-mail: 18902024977@163.com).}%
\thanks{Y.~Cai is with the School of Marine Science and Technology, Tianjin University, Tianjin 300072, China (e-mail: 1123227002@tju.edu.cn).}}

\markboth{IEEE Transactions on Vehicular Technology}%
{Li \MakeLowercase{\textit{et al.}}: Task-Importance-Guided Semantic Image Transmission for UAV Reconnaissance}

\maketitle

\begin{abstract}
Small objects can occupy few pixels in aerial images, yet their reconstruction matters for downstream detection. On bandwidth-limited unmanned aerial vehicle (UAV) links, image-level coding objectives give these regions no explicit priority, while an external saliency model or a diffusion sampler adds to the onboard workload. We propose a semantic image codec that learns regional importance during training. A box-supervised estimator with $0.558$ million parameters weights the distortion term. A single training parameter, $\mathrm{mix}$, interpolates between uniform and importance-weighted distortion while the entropy model estimates the rate independently. The deployed encoder requires neither the estimator nor a detector. On the COCO subset, the task-oriented settings reduce target-region learned perceptual image patch similarity (LPIPS) by $3.0\%$ to $7.6\%$ relative to the variant without importance weighting. Background LPIPS changes by at most $3.5\%$, and bitrate stays within $7\%$ of that variant. At $\mathrm{mix}=0.5$, average precision (AP) retention reaches $51.6\%$, compared with $43.3\%$ for the variant. On UAV imagery, our codec exceeds ResULIC by $2.72$~dB in peak signal-to-noise ratio (PSNR) at a comparable bitrate and matches HiFiC in multi-scale structural similarity (MS-SSIM) at about $66\%$ lower bitrate. In channel simulations, giving the hyperprior stronger Bose--Chaudhuri--Hocquenghem (BCH) protection yields zero observed image losses at the tested signal-to-noise ratios (SNRs) of $6$~dB and above, using $23.5\%$ fewer transmitted bits than uniform strong protection.
\end{abstract}


\begin{figure}[!t]
  \centering
  \includegraphics[width=\columnwidth]{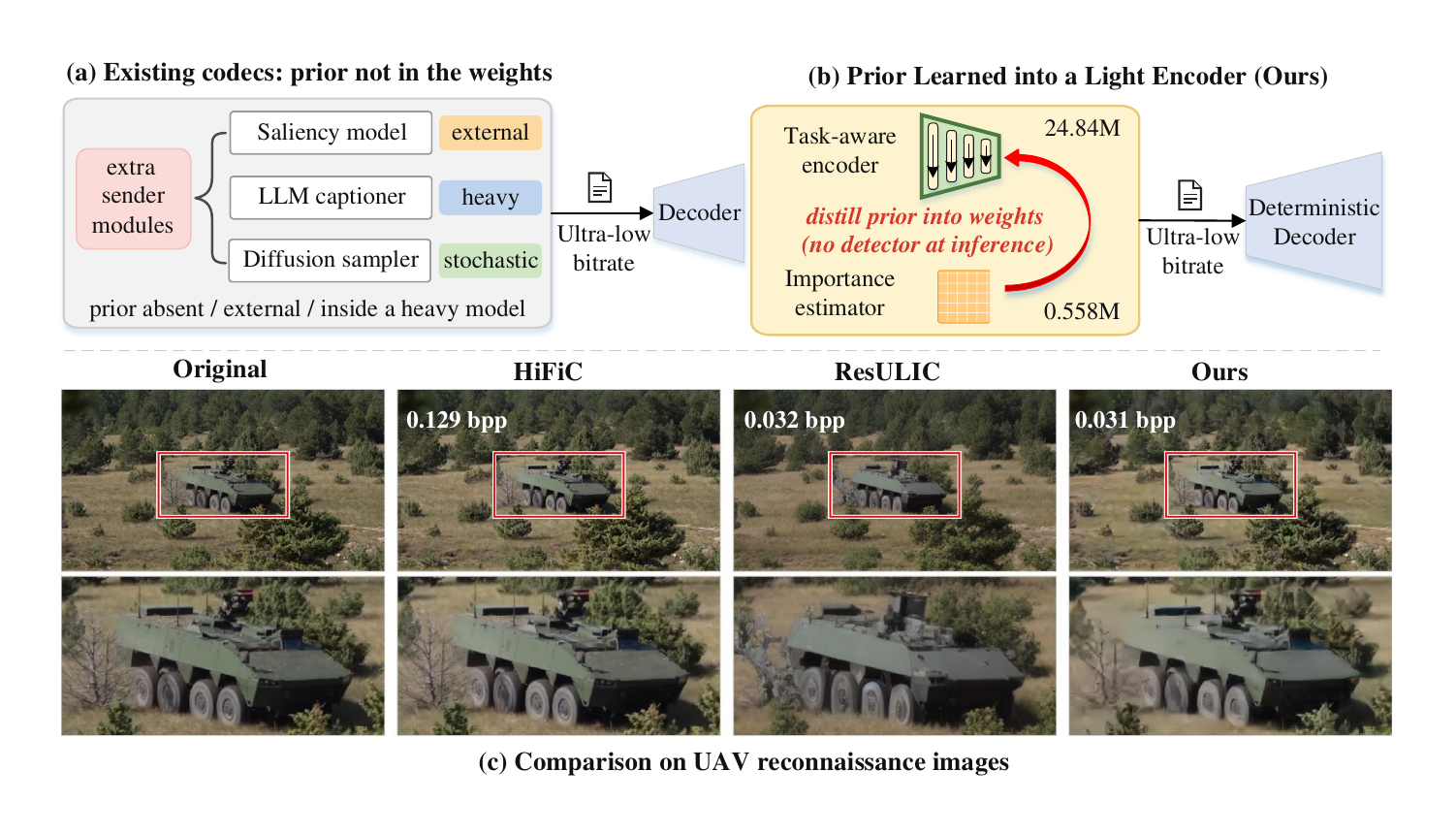}
  \caption{Task priors in aerial image compression. (a) Existing senders use a saliency model, an LLM captioner, or a diffusion sampler. (b) A training-only estimator with $0.558$ million parameters supervises a $24.84$\,M-parameter encoder. (c) The $\times2$ crops show the region outlined in red. At comparable bitrates, our codec preserves the original contour more closely than ResULIC. HiFiC uses about four times our bitrate on this image.}
  \label{fig:motivation}
\end{figure}

\section{Introduction}
\label{sec:intro}

\IEEEPARstart{A}{erial} images transmitted by unmanned aerial vehicles (UAVs) allow a ground station to monitor traffic and interpret a scene while the aircraft is still in flight~\cite{SC_survey_2022,DeepSC_2021,DeepJSCC_2019}. On a downlink operating at kilobits per second, the encoder must compress each frame within the available bandwidth and the computing budget of the aircraft. At $0.03$ bits per pixel (bpp), a $256\times256$ image has a budget of about 1966 bits for everything in the frame, from background texture to the outline of a small object. For a downstream detector, losing that outline can matter more than losing a similarly sized patch of texture, even when the two errors have comparable effects on an image quality score.

Conventional codecs select how to spend these bits by balancing bitrate against pixel distortion~\cite{VVC_2021,Balle_Hyperprior_2018}. Generative codecs also account for perceptual quality~\cite{HiFiC_2020,EGIC_ECCV2024}, allowing a reconstruction to look more realistic at a given bitrate along the rate--distortion--perception frontier~\cite{Blau_Michaeli_RDP_2019}. Both approaches usually measure quality across the frame. Improving a large textured region can therefore reduce the average error even if an object boundary remains blurred. Region-of-interest (ROI) and saliency methods~\cite{Patel_Saliency_WACV2021,ROI_Zhu_2015} make the spatial preference explicit by weighting selected regions more heavily. Fig.~\ref{fig:motivation}(a) illustrates why this is costly for an airborne encoder. The sender must receive an ROI mask for the current image or run a separate model to estimate saliency before encoding.

Other systems train the encoder for one or more downstream tasks~\cite{Tang_SemCom_2024,Zhang_MultiTask_2024}. At the physical layer, importance scores can also determine which symbols receive protection~\cite{Liu_Importance_2024}. Prior work applies these ideas to UAV detection~\cite{Song_UAV_SemCom_2025} and to image transmission on aerial and vehicular links~\cite{Yang_UAV_Image_2026,TVT_ImageSemantic_2026,TVT_PreNetJSCC_2026,TVT_VehicularImage_2026,TVT_ImageRate_2024}. Generative systems~\cite{LLM_SC_UnderwaterImage2024,ULGIC_2024} use a large language model (LLM) to describe salient content or a diffusion model to synthesize detail. As Fig.~\ref{fig:motivation}(a) shows, either choice adds an inference step at the sender. Semantic image synthesis models instead generate an image directly from a semantic label map~\cite{OASIS_IJCV2022,SDM_TMM2026}. The crop in Fig.~\ref{fig:motivation}(c) illustrates a separate limitation. ResULIC renders a recognizable scene at a comparable bitrate, but the reconstructed object has a different contour. A realistic appearance can therefore coexist with a change in the local evidence available to the receiver.

To address these limitations, we use bounding boxes to teach the encoder which regions to preserve during training (Fig.~\ref{fig:motivation}(b)). An auxiliary estimator predicts a spatial importance map from the encoder features. A scalar, $\mathrm{mix}\in[0,1]$, interpolates between uniform and importance-weighted distortion, while the entropy model continues to estimate the cost of coding all quantized latents. Each setting is trained separately. Once training is complete, the aircraft runs the encoder without the estimator or a detector, and the ground station reconstructs the image deterministically. The source objective gives greater weight to errors in regions identified during training. Channel protection depends on how far a packet loss propagates. Losing a spatial packet affects one block, whereas losing the hyperprior prevents decoding of the whole image. We evaluate these choices on 100 Common Objects in Context (COCO) validation images, 30 separate UAV images, and a simulated noisy link.

The main contributions of this work are summarized as follows.
\begin{itemize}
    \item We develop an asymmetric codec that confines airborne encoding to one forward pass and moves generative reconstruction to the ground station. The deployed encoder requires $6.42$~GMACs per $256\times256$ image. On the 30 UAV images, the codec exceeds ResULIC by $2.72$~dB in PSNR and matches HiFiC in MS-SSIM at about $66\%$ lower bitrate.
    \item We train an importance estimator with $0.558$ million parameters using bounding box annotations. Its predictions weight the reconstruction error during training. The resulting encoder operates without boxes, a saliency map, or an auxiliary task model at inference.
    \item We introduce a single parameter that controls the contribution of regional distortion independently of the rate estimate. On COCO, task weighting reduces target-region LPIPS by $3.0\%$ to $7.6\%$ relative to the unweighted variant, while bitrate stays within $7\%$ of that variant.
    \item We allocate error correction according to the effect of a lost packet. The hyperprior uses a stronger BCH code ($t=10$) than the spatial blocks ($t=7$). In simulation, this allocation transmits $23.5\%$ fewer bits than uniform strong protection. Both schemes give zero observed image losses at the tested SNRs of $6$~dB and above.
\end{itemize}

\section{Related Work}
\label{sec:related}

\subsection{Image Compression and Spatial Bit Allocation}

Versatile Video Coding (VVC)~\cite{VVC_2021} and learned entropy coding~\cite{Minnen_2018,Balle_Hyperprior_2018} balance bitrate against pixel distortion. The scale hyperprior~\cite{Balle_Hyperprior_2018} and its autoregressive extension~\cite{Minnen_2018} estimate the cost of coding image latents. Generative codecs~\cite{HiFiC_2020,MS_ILLM_2023,EGIC_ECCV2024} incorporate perceptual quality, allowing different reconstructions at a given bitrate along the rate--distortion--perception frontier~\cite{Blau_Michaeli_RDP_2019}. In image super-resolution, diffusion sampling guided by the low-resolution observation helps preserve the structure of recovered detail~\cite{Huang_TCDM_TIP2026}. ROI and saliency methods~\cite{Patel_Saliency_WACV2021,ROI_Zhu_2015} assign explicit spatial priorities by weighting distortion or redistributing bits using a supplied mask or a predicted map. However, image-wide objectives can favor background texture over small objects, while the spatially selective alternatives require an ROI mask or an additional saliency predictor at inference.

\subsection{Task-Oriented Semantic Communication}

Task-oriented semantic communication uses contrastive objectives to retain information needed downstream~\cite{Tang_SemCom_2024} or trains a shared encoder for multiple tasks and modalities~\cite{Zhang_MultiTask_2024}. Joint source-channel codecs learn to transmit images across noisy links~\cite{DeepJSCC_2019,SwinJSCC_2024}. Downstream benchmarks also document the loss of task accuracy under severe compression~\cite{Zhang_CompressedVLM_ICML2026}. Importance estimates also guide symbol protection in orthogonal frequency-division multiplexing links~\cite{Liu_Importance_2024}. Aerial detectors use shallow position and saliency cues for localization~\cite{Li_LRFPN_IJCNN2024} and select and combine frequency features~\cite{Weng_Frequency_TAI2024}. Aerial systems use knowledge graphs for detection~\cite{Song_UAV_SemCom_2025} or allocate resources for image transmission~\cite{Yang_UAV_Image_2026}. Other designs adapt rates, tokens, or codecs~\cite{TVT_ImageSemantic_2026,TVT_VehicularImage_2026,TVT_ImageRate_2024}, and PreNet-aided DF-JSCC adapts to dynamic channels~\cite{TVT_PreNetJSCC_2026}. Generative systems~\cite{LLM_SC_UnderwaterImage2024,ULGIC_2024} use semantic descriptions or diffusion priors to reconstruct images at low bitrates. However, symbol-level protection~\cite{Liu_Importance_2024} cannot recover spatial detail already lost during encoding, and generative approaches that run a captioner or sampler at the sender increase the onboard computing cost.

\section{System Model and Proposed Method}
\label{sec:method}

\begin{figure*}[t]
  \centering
  \includegraphics[width=0.9\linewidth]{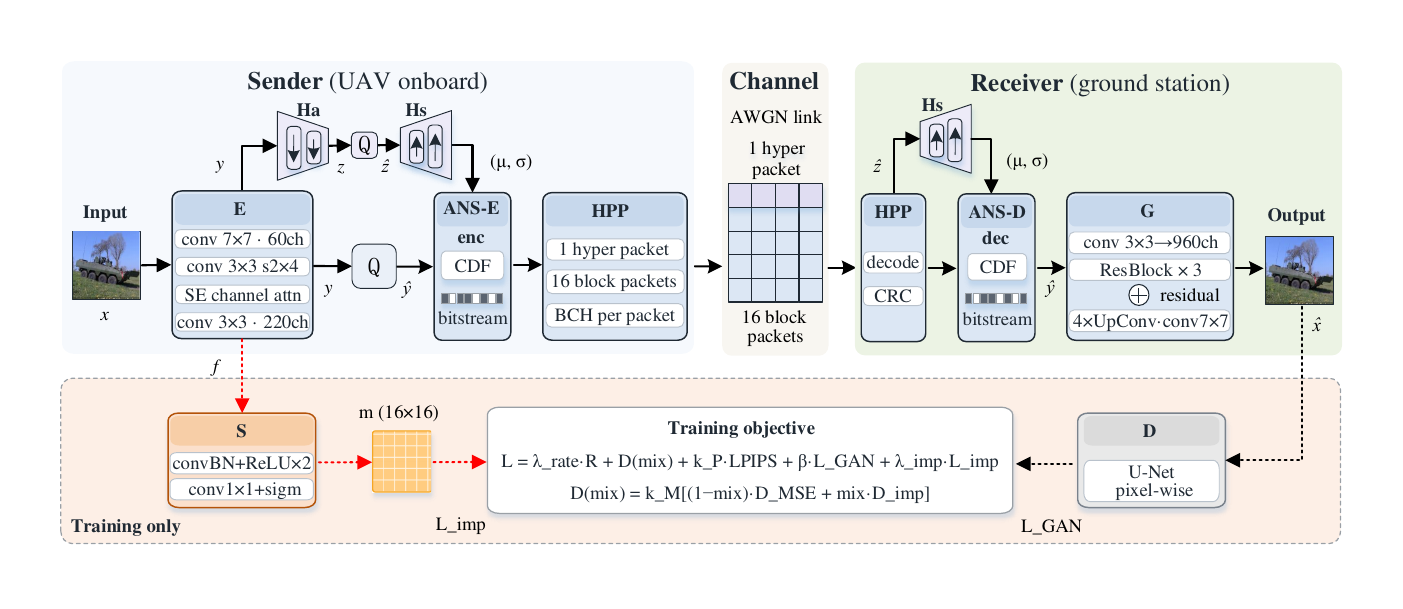}
  \caption{Codec architecture. Solid lines show the path from the airborne sender to the ground receiver at inference. Dashed lines indicate training operations. Bounding boxes supervise the importance estimator $\mathcal{S}$. Its output $m$ is normalized to $\mathbf{w}$ and weights the distortion with the gradient stopped (red dashed line). The discriminator $\mathcal{D}$ provides adversarial supervision. HPP denotes hyperprior-priority protection.}
  \label{fig:arch}
\end{figure*}

\noindent\textbf{Overall.} Fig.~\ref{fig:arch} shows how the source codec and channel protection operate during training and inference. The asymmetric architecture places the encoder on the aircraft and the deterministic decoder at the ground station. During training, bounding box annotations supervise an importance estimator, and $\mathrm{mix}$ controls how its output weights regional distortion. At inference, the sender uses asymmetric numeral systems (ANS) to encode the quantized latents without running the estimator. The hyperprior-priority protection (HPP) module assigns a stronger code to the hyperprior than to the spatial packets because the receiver needs the hyperprior to decode every block.

\subsection{Asymmetric Codec Architecture}
\label{sec:system}

\noindent\textbf{Source Representation.} Let $\mathbf{x}\in\mathbb{R}^{3\times H\times W}$ denote the input image. Following the semantic communication model~\cite{DeepSC_2021}, the sender encodes it as $\mathbf{y}=\mathcal{E}(\mathbf{x})$. The channel-attention encoder has $C$ bottleneck channels and produces the quantized latent $\hat{\mathbf{y}}\in\mathbb{Z}^{C\times H/16\times W/16}$. After transmission, the receiver decodes the bitstream and reconstructs the image from the recovered latent $\hat{\mathbf{y}}'$. For an error-free channel, the reconstruction is
\begin{equation}
\hat{\mathbf{x}}=\mathcal{G}\big(\mathcal{Q}(\mathcal{E}(\mathbf{x}))\big),
\label{eq:deterministic}
\end{equation}
where $\mathcal{Q}$ denotes uniform quantization. The decoder maps each recovered bitstream to a unique reconstruction without stochastic sampling.

\noindent\textbf{Air-to-Ground Channel.} The signal reaches the receiver through a UAV air-to-ground channel. Let $f_c$ be the carrier frequency and $d$ the transmitter--receiver distance. The large-scale path loss follows the free-space model:
\begin{equation}
A(d)=\left(\frac{4\pi d f_c}{c}\right)^{2},
\label{eq:pathloss}
\end{equation}
where $c$ is the speed of light. The log-distance generalization of Eq.~\eqref{eq:pathloss} is $A(d)=A_0\,(d/d_0)^{\gamma}$, where $A_0$ is the path loss at reference distance $d_0$ and $\gamma\in[2,5]$ depends on the low-altitude environment~\cite{UAV_Channel_3GPP}.
A UAV air-to-ground link usually has a line-of-sight (LOS) component, so small-scale fading is described by the Rician model. The channel frequency response is
\begin{equation}
h(f)=\sqrt{\frac{K}{K+1}}\,e^{j\phi}+\sqrt{\frac{1}{K+1}}\,\tilde{h}(f),
\label{eq:rician}
\end{equation}
where $K$ is the Rician factor, $\tilde{h}(f)$ is the complex Gaussian scattering component with zero mean and unit variance, and $e^{j\phi}$ is the deterministic line-of-sight phase. As $K\to0$, the model reduces to Rayleigh fading. Relative motion of the UAV introduces a Doppler shift.

\noindent\textbf{Received Signal.} The signal-to-noise ratio (SNR) at the receiver is
\begin{equation}
\mathrm{SNR}=\frac{P_{\mathrm{rx}}}{N_0B}=\frac{P_{\mathrm{tx}}}{A(d)\cdot N_0B},
\label{eq:snr}
\end{equation}
where $P_{\mathrm{rx}}$ is the received power, $P_{\mathrm{tx}}$ the transmit power, $N_0$ the noise power spectral density, and $B$ the channel bandwidth. The frequency-domain representation of the transmitted signal after the channel is
\begin{equation}
\mathbf{s}'(f)=h(f)\,\mathbf{s}(f)+\mathbf{n}(f),
\label{eq:received}
\end{equation}
where $\mathbf{s}(f)$ is the transmitted signal, $h(f)$ is given by Eq.~\eqref{eq:rician}, and $\mathbf{n}(f)$ is additive white Gaussian noise (AWGN). The experiments use the AWGN case of Eq.~\eqref{eq:received}, with $h(f)\equiv1$. Rician fading and Doppler shift are part of the system model and remain outside the experimental evaluation.

\noindent\textbf{Computational Budget.} Let $P_{\mathrm{enc}}\le P_{\max}$ and $C_{\mathrm{enc}}\le C_{\max}$ denote the limits on sender parameter count and forward computation, respectively. Excluding the shared hyperprior synthesis network ($11.5$\,M parameters), the encoder has $13.34$\,M parameters and the generative decoder has $57.2$\,M. Encoding one frame requires $C_{\mathrm{enc}}\approx6.42$ giga multiply--accumulate operations (GMACs), including hyperprior analysis and the two synthesis branches used to obtain the rate parameters. The generative decoder runs at the receiver. With the shared network included, the encoder and decoder have $24.84$\,M and $68.72$\,M parameters, respectively (Section~\ref{sec:exp-complexity}). Adding the $0.558$\,M importance estimator brings the training-time encoder to $25.40$\,M parameters. The operating points in Section~\ref{sec:tilt} address the rate--distortion--perception (RDP) tradeoff $\mathcal{F}(R)$~\cite{Blau_Michaeli_RDP_2019} discussed in Section~\ref{sec:related}.

\noindent\textbf{Codec Components.} The encoder backbone, hyperprior, and decoder follow established designs~\cite{Balle_Hyperprior_2018,HiFiC_2020}. We use the mean-normalized map $\mathbf{w}$ from $\mathcal{S}$ (Eqs.~\eqref{eq:norm} and~\eqref{eq:importance}) to weight distortion through Eq.~\eqref{eq:mix}. Section~\ref{sec:protection} describes the separate protection of the hyperprior stream. ROI and saliency codecs~\cite{Patel_Saliency_WACV2021,ROI_Zhu_2015} supply a mask or predictor at inference. Our encoder learns the weighting during training. Compared with LLM and diffusion schemes~\cite{ULGIC_2024,LLM_SC_UnderwaterImage2024}, our codec uses a deterministic reconstruction path (Eq.~\eqref{eq:deterministic}). Within the generative compression objective~\cite{HiFiC_2020,EGIC_ECCV2024}, the spatial weights apply only to distortion.

\noindent\textbf{Channel Attention Encoder.} Five convolutional blocks increase the channel counts from $60$ to $120$, $240$, $480$, and $960$. The first uses a $7\times7$ kernel with stride $1$. The next four use $3\times3$ kernels with stride $2$, reducing the resolution from $H\times W$ to $H/16\times W/16$. A final $3\times3$ convolution with stride $1$ produces $\mathbf{y}$ with $C=220$ channels. All layers use reflection padding, and each block uses channel normalization. Blocks two through five include squeeze-and-excitation attention~\cite{SENet_CVPR2018} with global pooling, two $1\times1$ gating layers, and a sigmoid. These four modules add about 0.15\,M parameters, roughly $2\%$ of the 7.6\,M-parameter encoder body (5.3~GMACs). Section~\ref{sec:exp-complexity} gives the total sender cost.

\noindent\textbf{Hyperprior Entropy Model.} The hyperprior model~\cite{Balle_Hyperprior_2018} estimates the rate. The analysis network downsamples $\mathbf{y}$ by a further factor of four to obtain the hyper latent $\mathbf{z}$, at $H/64\times W/64$. The synthesis network uses two branches to output the mean $\boldsymbol{\mu}$ and scale $\boldsymbol{\sigma}$ of each latent, with $\boldsymbol{\sigma}$ clamped at a lower bound of $0.11$. Each latent is thus a conditionally independent Gaussian. During training, uniform noise $\mathcal{U}(-0.5,0.5)$ is added to the latents as a continuous relaxation of quantization for entropy estimation. At inference time the latents are rounded directly and written losslessly by the ANS entropy coder. The Gaussian probability mass assigned to a quantization bin is
\begin{equation}
P(\hat y_{i})=\mathrm{CDF}\!\Big(\tfrac{\hat y_{i}-\mu_{i}+0.5}{\sigma_{i}}\Big)-\mathrm{CDF}\!\Big(\tfrac{\hat y_{i}-\mu_{i}-0.5}{\sigma_{i}}\Big),
\label{eq:likelihood}
\end{equation}
where CDF denotes the cumulative distribution function.

\noindent\textbf{Rate Estimation.} From Eq.~\eqref{eq:likelihood}, the estimated bitrate in bpp is the sum of the rates for the main and hyper latents,
\begin{equation}
\begin{aligned}
R &= \underbrace{\frac{1}{H\cdot W}\sum_{i}-\log_2 P(\hat y_{i})}_{R_{\mathbf{y}}} \\
  &\quad +\underbrace{\frac{1}{H\cdot W}\sum_{k}-\log_2 P_{\mathbf{z}}(\hat z_{k})}_{R_{\mathbf{z}}},
\end{aligned}
\label{eq:rate}
\end{equation}
where $P_{\mathbf{z}}(\cdot)$ is the per-channel independent non-parametric factorized density of the hyper latent $\mathbf{z}$. $R_{\mathbf{z}}$ and $R_{\mathbf{y}}$ enter the training loss together and remain consistent with the bitstream written by the entropy coder, $\mathrm{ANS}(\hat{\mathbf{z}})\parallel\mathrm{ANS}(\hat{\mathbf{y}})$. During entropy coding, the predicted scale $\sigma_i$ is quantized onto a log-uniform table of 64 scales, from which a static CDF table is generated.

\noindent\textbf{Global Residual Decoder.} The ground receiver uses a deterministic upsampling network. Following prior work on decoder capacity at very low bitrates~\cite{Microdosing_BMVC2021}, we use 3 residual blocks with 960 channels and about 50.2\,M parameters in the residual stack. The smaller stack reduces computation and stabilizes training. After channel normalization, a $3\times3$ convolution (\texttt{conv\_init}) projects the quantized latent $\hat{\mathbf{y}}$ to 960 channels. A global skip connection spans the 3 residual blocks (\texttt{ResBlocks}). The 4 transposed convolution stages (\texttt{UpConv}) increase resolution and reduce the channel count from $960$ to $480$, $240$, $120$, and $60$ in succession. A final $7\times7$ convolution (\texttt{conv\_out}) produces a three-channel image.

\noindent\textbf{Discriminator.} The U-Net pixel-wise discriminator replaces the traditional patch-level discriminator~\cite{MS_ILLM_2023}. The quantized latent is first projected by a $3\times3$ convolution into a 12-channel context, nearest-neighbor upsampled to full resolution, and concatenated with the image. The result is passed through four levels of convolutional downsampling and four levels of transposed-convolutional upsampling with skip connections, recovering a $256\times256$ per-pixel score. Each pixel receives an independent real/fake signal, making the generative gradients spatially more precise.

\noindent\textbf{Training Objective.} We train the codec end to end in two stages. Stage 1 is rate--distortion plus perceptual pretraining, optimizing only the rate loss, the MSE, and the learned perceptual image patch similarity (LPIPS). Stage 2 loads the Stage 1 weights, introduces the U-Net pixel-wise discriminator for non-saturating generative adversarial network (GAN) fine-tuning, and trains the importance estimator at the same time. The total loss is
\begin{equation}
\begin{aligned}
L &= \lambda_{\mathrm{rate}}\,R + D(\mathrm{mix}) + k_P\,\mathrm{LPIPS} \\
  &\quad + \beta\,L_{\mathrm{GAN}} + \lambda_{\mathrm{imp}}\,L_{\mathrm{imp}},
\end{aligned}
\label{eq:loss}
\end{equation}
where $R=R_{\mathbf{y}}+R_{\mathbf{z}}$ is the rate estimated by the entropy model (Eq.~\eqref{eq:rate}), $D(\mathrm{mix})$ is the distortion defined in Section~\ref{sec:tilt}, and $L_{\mathrm{imp}}$ is the MSE between the estimator output $m$ and the target map $\mathrm{GT}$ (Section~\ref{sec:importance}). The generator loss $L_{\mathrm{GAN}}$ uses the pixel-wise discriminator $\mathcal{D}$. The discriminator loss $L_D$ uses non-saturating binary cross-entropy on real and reconstructed images.

\subsection{Task-Driven Importance Prior}
\label{sec:importance}

\noindent\textbf{Regional Supervision.} Uniform distortion weighting assigns the same penalty to an error of a given magnitude inside or outside an annotated box. We use the training annotations to distinguish these regions. The resulting encoder needs no detector, saliency model, or box annotation at inference.

\noindent\textbf{Supervision From Bounding Boxes.} Formally, let $\mathcal{B}_k$ be the set of pixels covered by the $k$-th target box, considering UAV-related targets (people, vehicles, aircraft, ships, and so on). The importance target map $\mathrm{GT}$ assigns a high weight $w_{\mathrm{obj}}$ inside the target boxes and a low weight $w_{\mathrm{bg}}$ to the background (weight difference $\Delta w\triangleq w_{\mathrm{obj}}-w_{\mathrm{bg}}$). It is then downsampled to the latent grid:
\begin{equation}
\begin{aligned}
\mathrm{GT}_{ij} &= \mathrm{renorm}\big(\mathrm{avgpool}_{16}(w_{\mathrm{bg}}\\
 &\qquad + \Delta w\,\mathbf{1}[(u,v)\in\textstyle\bigcup_k \mathcal{B}_k])\big),
\end{aligned}
\label{eq:gt}
\end{equation}
where $\mathbf{1}[\cdot]$ is the indicator function, $(u,v)$ are pixel coordinates, $(i,j)$ the pooled grid indices, and $(w_{\mathrm{bg}},w_{\mathrm{obj}})=(0.2,1.0)$. 

\noindent\textbf{Weight Normalization.} After $\mathrm{avgpool}_{16}$ onto the $H/16\times W/16$ grid, a per-image peak alignment $\mathrm{renorm}(\cdot)$ maps the pooled values linearly from their $[\min,\max]$ to $[0.2,1.0]$, so the best-covered grid cell takes the full weight $1.0$ and small targets are not diluted by $16\times16$ pooling. A per-image mean normalization $\mathrm{norm}(\cdot)$ then turns the raw map $m$ of Eq.~\eqref{eq:importance} into the weights $\mathbf{w}$:
\begin{equation}
w_{ij} = \frac{m_{ij}}{\frac{1}{IJ}\sum_{ij} m_{ij}},\qquad \mathbb{E}[w]\approx 1,
\label{eq:norm}
\end{equation}
where $I\times J=H/16\times W/16$ is the latent grid, so the weights have mean $1$ and do not change the effective distortion weight $k_M$ of Eq.~\eqref{eq:mix}. 

\noindent\textbf{Importance-Weighted Distortion.} During training, $\mathbf{w}$ is computed from the stop-gradient output $\mathrm{sg}[m]$ of the estimator $\mathcal{S}$ ($\mathrm{sg}[\cdot]$ leaves the forward value unchanged and propagates no gradient), and $\mathrm{GT}$ serves only to supervise $\mathcal{S}$ (Section~\ref{sec:importance}). At inference the rate--distortion path computes no distortion and needs no importance map, because the task prior is internalized into the encoder weights. The importance-weighted distortion is defined as
\begin{equation}
D_{\mathrm{imp}}=\mathbb{E}\left[ \mathbf{w}\odot \overline{\mathrm{MSE}}_{\mathrm{lat}}\right],
\label{eq:imp_distortion}
\end{equation}
where $\overline{\mathrm{MSE}}_{\mathrm{lat}}$ downsamples the per-pixel mean squared error (MSE) onto the $H/16\times W/16$ latent grid and $\odot$ is the element-wise product. A weight $w>1$ increases the cost of a local reconstruction error in the training objective.

\noindent\textbf{Importance Estimator.} The estimator $\mathcal{S}$ takes the deepest encoder features $\mathbf{f}\in\mathbb{R}^{960\times H/16\times W/16}$ and predicts an importance map at resolution $H/16\times W/16$. Its three convolutional layers comprise two blocks with batch normalization and ReLU, followed by a final convolution and a sigmoid. The estimator has $0.558$ million parameters. During training, bounding boxes supervise its output, which serves as a fixed spatial weight in the distortion term. The encoder can then run independently at inference. The predicted importance is
\begin{equation}
m_{ij} = 0.2 + 0.8\,\mathrm{Sig}\!\Big(\varphi(\mathbf{f})\Big)_{ij}\in[0.2,1.0],
\label{eq:importance}
\end{equation}
where $\varphi(\cdot)$ is a convolutional mapping, $\mathrm{Sig}(\cdot)$ the sigmoid function, and $m_{ij}$ the raw importance map; $m$ is then normalized per image by its mean as in Eq.~\eqref{eq:norm} to give $\mathbf{w}$.

\noindent\textbf{Auxiliary Supervision.} The training objective of $\mathcal{S}$ is to minimize the MSE between its output and the task target map of Eq.~\eqref{eq:gt}; the annotation boxes serve only as a training signal, and once training is complete task localization is fixed with the encoder weights. A reconstruction-error self-supervised objective would instead drift with $\hat{\mathbf{x}}$ and has a self-defeating fixed point, since flattening the reconstruction error yields a uniform allocation. $L_{\mathrm{imp}}$ applies the stop-gradient operator $\mathrm{sg}[\cdot]$ to the encoder features. The design point and its rationale are given in Section~\ref{sec:system}.

\subsection{Single-Parameter Task Tilt}
\label{sec:tilt}

\noindent\textbf{Distortion Interpolation.} Beyond the edge constraints of Section~\ref{sec:system}, distortion and perception must be traded off along the RDP frontier $\mathcal{F}(R)$~\cite{Blau_Michaeli_RDP_2019} (Section~\ref{sec:related}). We therefore seek a family of distortion terms $D(\mathrm{mix})$ parameterized by the scalar $\mathrm{mix}$, such that
\begin{equation}
D(\mathrm{mix}) = k_M\Big[(1-\mathrm{mix})\,D_{\mathrm{MSE}} + \mathrm{mix}\,D_{\mathrm{imp}}\Big],
\label{eq:mix}
\end{equation}
where $D_{\mathrm{MSE}}$ is full-image pixel-wise MSE, $D_{\mathrm{imp}}$ is the weighted distortion in Eq.~\eqref{eq:imp_distortion}, and $k_M$ sets the overall distortion weight. At $\mathrm{mix}=0$, distortion is uniform. At $\mathrm{mix}=1$, it is fully importance-weighted. We train a separate model for each of the five values $0$, $0.25$, $0.5$, $0.75$, and $1$ (Section~\ref{sec:discussion}). For any $\mathrm{mix}>0$, the parameter controls the contribution of the weighted term. Section~\ref{sec:exp-e2} compares these operating points. We report $\mathrm{mix}=0.5$ as a representative setting.

\noindent\textbf{Rate Estimation Across Settings.} Equation~\eqref{eq:rate} estimates the rate from symbol probabilities for all values of $\mathrm{mix}$. The training penalty therefore applies to the full estimated bitrate. The encoder learns the spatial weights during training, so inference requires no auxiliary module. The separately trained models sample different spatial weightings at similar bitrates. They do not define a continuous path along $\mathcal{F}(R)$.

\noindent\textbf{Gradient Flow.} Normalizing the weights to a mean of 1 gives $k_M$ and $\mathrm{mix}$ distinct roles. The former sets the distortion scale, and the latter controls the contribution of the weighted branch. Equation~\eqref{eq:imp_distortion} treats the map as fixed, so only $L_{\mathrm{imp}}$ in Eq.~\eqref{eq:loss} trains the estimator. Otherwise, downweighting high-error regions would reduce the objective, particularly as $k_M\cdot\mathrm{mix}$ grows. Applying $\mathrm{sg}[\cdot]$ to the encoder features also prevents the auxiliary loss from updating the encoder.

\subsection{Hyperprior-Priority Channel Protection}
\label{sec:protection}

\noindent\textbf{Protection Criterion.} The spatial map in Sections~\ref{sec:importance} and~\ref{sec:tilt} weights reconstruction distortion. On the channel in Section~\ref{sec:system}, protection depends on how far a packet error propagates. The hyperprior therefore receives stronger forward error correction (FEC), while all spatial blocks use the same code. An optional branch can vary protection across blocks using the importance map at additional signaling and computational cost. In the configurations tested in Section~\ref{sec:exp-e5}, stronger block protection does not further reduce the image loss rate (Table~\ref{tab:e6}).

\noindent\textbf{Hyperprior Protection.} The hyperlatent stream $b_h=\mathrm{ANS}(\hat{\mathbf{z}})$ supplies the parameters $(\boldsymbol{\mu},\boldsymbol{\sigma})$ needed to decode every block of $\hat{\mathbf{y}}$. It therefore receives the strongest code, $\mathrm{BCH}(127,57)$. The block stream $b_b=\mathrm{ANS}(\hat{\mathbf{y}}\mid\boldsymbol{\mu},\boldsymbol{\sigma})$ is packed into 16 independent packets on a $4\times4$ grid, limiting each packet loss to one block. The comparison in Section~\ref{sec:exp-e5} supports the resulting allocation of $t_{\mathrm{hyper}}=10$ for the hyperprior and $t_{\mathrm{block}}=7$ for spatial blocks (Table~\ref{tab:e6}).

\noindent\textbf{Spatial Block Protection.} All 16 block packets use a shortened binary BCH code with correction capability $t=t_{\mathrm{block}}=7$, defined over $\mathrm{GF}(2^7)$ with length $n=127$ and primitive polynomial $x^7+x+1$; it is denoted $\mathrm{BCH}(127,k_c)$, where $k_c=127-7t$ is the number of information bits. Each codeword needs $7t$ parity bits, so $t=7$ gives $k_c=78$ and a coding efficiency of $61.4\%$, while $t=10$ gives $k_c=57$ and $44.9\%$. The shortened code adapts its length to the payload: a packet no longer than $k_c$ bits is one codeword, and a longer one (the hyperprior packet always, block packets on large images often) is split into independently corrected $k_c$-bit codewords. A failed codeword in a block packet declares the whole block lost (soft degradation, below), while a failed hyperprior codeword loses the entire image, consistent with the ``hyperprior priority'' grading. 

\noindent\textbf{Error Correction and Verification.} A repetition code letting every bit tolerate $t$ corrupted copies would need redundancy $r\approx2t+1$; $\mathrm{BCH}(127,78)$ instead corrects 7 errors within a 127-bit codeword at $61.4\%$ efficiency, its resistance coming from algebraic structure rather than redundancy amplification. The sender computes $\mathbf{c}=\mathrm{BCH}_{t}(b)$ for each packet $b$; the receiver performs BCH decoding (Berlekamp--Massey for the error-locator polynomial, Chien search for correction) and then a CRC-16 check as a backstop, which catches mis-corrections with a miss rate on the order of $2^{-16}$.

\noindent\textbf{Reconstruction After Block Loss.} When CRC verification or BCH decoding fails for a spatial block, the receiver fills its latent values with the hyperprior mean $\boldsymbol{\mu}$. The affected area becomes smoother, while the rest of the image remains decodable. A hyperprior packet failure prevents reconstruction of the entire image. Section~\ref{sec:exp-e5} compares these outcomes with ANS desynchronization on an unprotected link. For a given received bitstream, decoding remains deterministic. Algorithm~\ref{alg:transceiver} summarizes the sender, channel, and receiver operations in Sections~\ref{sec:system} through~\ref{sec:protection}.
\begin{algorithm}[!t]
\caption{Image encoding, transmission, and decoding}
\label{alg:transceiver}
\begin{algorithmic}[1]\footnotesize
\REQUIRE Image $\mathbf{x}$; encoder $\mathcal{E}$; hyperprior $\mathcal{H}=\{\mathcal{H}_a,\mathcal{H}_s^{\mu},\mathcal{H}_s^{\sigma}\}$; estimator $\mathcal{S}$ (training only); decoder $\mathcal{G}$; channel $h(f)$
\STATE \textbf{Sender}:
\STATE \quad $(\mathbf{y},\mathbf{f})\leftarrow\mathcal{E}(\mathbf{x})$, with $\mathbf{f}$ the deep features
\STATE \quad \textbf{[training only]} $\mathbf{w}\leftarrow\mathcal{S}(\mathbf{f})$ (Eqs.~\eqref{eq:norm},~\eqref{eq:importance}); after training the encoder weights carry its effect
\STATE \quad $\hat{\mathbf{z}}\leftarrow\mathcal{Q}(\mathcal{H}_a(\mathbf{y}))$; $(\boldsymbol{\mu},\boldsymbol{\sigma})\leftarrow\big(\mathcal{H}_s^{\mu}(\hat{\mathbf{z}}),\mathcal{H}_s^{\sigma}(\hat{\mathbf{z}})\big)$, clamping $\boldsymbol{\sigma}\ge0.11$
\STATE \quad $\hat{\mathbf{y}}\leftarrow\mathcal{Q}(\mathbf{y})$; $b\leftarrow\mathrm{ANS}(\hat{\mathbf{z}})\parallel\mathrm{ANS}(\hat{\mathbf{y}}\mid\boldsymbol{\mu},\boldsymbol{\sigma})$
\STATE \textbf{Channel}: 16 block packets $+$ 1 hyperprior packet, each with a cyclic redundancy check (CRC); $\mathrm{BCH}(127,78)$ ($t=7$) for block packets and $\mathrm{BCH}(127,57)$ ($t=10$) for the hyperprior packet (Section~\ref{sec:protection}); transmit over Eq.~\eqref{eq:received}, giving $b'$
\STATE \textbf{Receiver}: per-packet BCH decoding $+$ CRC check; blocks that fail are filled with the prior mean $\boldsymbol{\mu}$ (soft degradation); decode $\hat{\mathbf{z}}$, recover $(\boldsymbol{\mu},\boldsymbol{\sigma})$, decode $\hat{\mathbf{y}}$
\STATE \quad $\hat{\mathbf{x}}\leftarrow\mathcal{G}(\hat{\mathbf{y}})$ (Eq.~\eqref{eq:deterministic}), deterministic reconstruction
\RETURN $\hat{\mathbf{x}}$
\end{algorithmic}
\end{algorithm}

\section{Experimental Evaluation}
\label{sec:experiment}
\label{sec:exp-setup}

\noindent\textbf{Datasets.} We use a COCO~\cite{COCO_2014} subset with 10 object classes relevant to aerial imagery, approximately $60{,}000$ training images, and $2{,}500$ validation images. Bounding boxes supervise the importance estimator during training and define target regions during evaluation. We measure full-image quality, regional quality, and detection accuracy on the same 100 validation images at native resolution. For the channel experiment, we resize 30 of these images to $256\times256$ pixels. A separate set of 30 aerial images from DOTA~\cite{DOTA_CVPR2018} and VEDAI~\cite{VEDAI_2015} tests reconstruction quality outside COCO. These images were excluded from the training sets of the evaluated codecs.

\noindent\textbf{Evaluation Metrics.} We report PSNR for pixel fidelity, MS-SSIM for structural similarity, and LPIPS for perceptual distance. For regional LPIPS, we average the spatial distance map over pixels inside the union of annotated boxes (target) and over the remaining pixels (background, BG). A fixed pretrained Faster R-CNN evaluates images resized to a $512$-pixel short side with aspect ratio preserved. Detection uses COCO AP and AP$_{50}$, where the latter fixes the intersection-over-union threshold at $0.5$. Lower LPIPS and higher PSNR, MS-SSIM, and AP indicate better performance. We measure complexity in parameter count and multiply-accumulate operations (MACs) per pixel. Source rates are entropy estimates in bits per pixel (bpp) and agree with independently ANS-coded rates within $1\%$ before overhead. Channel rates include CRC-16, container overhead, and any error correction. The regional and detection estimates agree within $0.0008$~bpp. Tables~\ref{tab:region},~\ref{tab:rate_distortion}, and~\ref{tab:voc} use the same reported rates. Percentages use unrounded values.

\noindent\textbf{Implementation Details.} We train each stage for up to eight epochs on one NVIDIA RTX A6000 using batches of eight $256\times256$ crops. Adam uses a learning rate of $10^{-4}$, weight decay of $10^{-6}$, warmup, and cosine annealing. For a soft target of $0.03$~bpp, Eq.~\eqref{eq:loss} sets the rate penalty to $\lambda_A=8$ above the target and $\lambda_B=2^{-4}$ otherwise. We use $k_M=0.075\times2^{-5}$, $k_P=1$, $\beta=0.15$, and $\lambda_{\mathrm{imp}}=0.1$. Starting from the same Stage~1 weights, we train separate Stage~2 models with $\mathrm{mix}\in\{0,0.25,0.5,0.75,1\}$ and a baseline without an estimator. We monitor validation with an exponential moving average (decay $0.999$) and evaluate the generator's own weights. For complexity, we use published counts for DLF~\cite{DLF_ICCV2025}, StableCodec~\cite{StableCodec_ICCV2025}, and AEIC-ME from the AEIC comparison~\cite{AEIC_CVPR2026}. We count HiFiC~\cite{HiFiC_2020}, ResULIC~\cite{ULGIC_2024}, and our codec with the same tool. EGIC~\cite{EGIC_ECCV2024} reports parameters for the network body alone.

\let\IEEEstandardSubsection\subsection
\renewcommand{\subsection}[1]{\IEEEstandardSubsection[#1]{\textnormal{\bfseries #1}}}
\subsection{Main Results}
\label{sec:main-results}
\label{sec:exp-e3}

\begin{table}[t]
\centering
\caption{Reconstruction quality at each codec's measured bitrate on 30 aerial images from DOTA and VEDAI. Bold marks the best quality score in each column, including ties.}
\label{tab:uav_comparison}
\footnotesize
\setlength{\tabcolsep}{2pt}
\begin{tabular}{@{}lcccc@{}}
\toprule
Method & \shortstack{Rate\\(bpp)} & \shortstack{PSNR $\uparrow$\\(dB)} & MS-SSIM $\uparrow$ & LPIPS $\downarrow$ \\
\midrule
DiffEIC~\cite{DiffEIC_TCSVT2025} & 0.028 & 22.51 & 0.831 & 0.266 \\
StableCodec~\cite{StableCodec_ICCV2025} & 0.033 & 27.24 & 0.888 & \textbf{0.122} \\
ResULIC~\cite{ULGIC_2024} & 0.024 & 26.88 & 0.818 & 0.206 \\
HiFiC~\cite{HiFiC_2020} & 0.061 & 27.28 & 0.889 & 0.209 \\
SDM~\cite{SDM_TMM2026} & 0.173 & 12.95 & 0.468 & 0.496 \\
OASIS~\cite{OASIS_IJCV2022} & 0.173 & 13.59 & 0.486 & 0.487 \\
Ours & \textbf{0.021} & \textbf{29.59} & \textbf{0.891} & 0.231 \\
\bottomrule
\end{tabular}
\end{table}

\noindent\textbf{Reconstruction Quality on Aerial Images.} Table~\ref{tab:uav_comparison} shows the clearest gain in pixel fidelity. At the closest operating points, our codec reaches $29.59$~dB at $0.021$~bpp, compared with $26.88$~dB at $0.024$~bpp for ResULIC, $22.51$~dB at $0.028$~bpp for DiffEIC, and $27.24$~dB at $0.033$~bpp for StableCodec. HiFiC uses its released low-rate checkpoint with a nominal target of $0.14$~bpp. Matching its displayed MS-SSIM ($0.889$) takes about $66\%$ fewer bits at these operating points, and the PSNR advantage is $2.31$~dB. The ranking changes under LPIPS, where StableCodec scores $0.122$, ResULIC $0.206$, HiFiC $0.209$, and DiffEIC $0.266$, against $0.231$ for our codec. PSNR rewards agreement with the source pixels, whereas LPIPS compares learned image features. The lower pixel error thus coexists with a larger perceptual distance. The two semantic synthesis models, SDM and OASIS, use $0.173$~bpp, about $6.7$ times our bitrate, yet reach only $12.95$~dB and $13.59$~dB in PSNR, $0.468$ and $0.486$ in MS-SSIM, and $0.496$ and $0.487$ in LPIPS. Our codec exceeds them by $16.60$~dB and $15.96$~dB in PSNR and lowers LPIPS by more than half, showing that semantic synthesis trades fidelity to the source image for realistic appearance at a much higher rate.

\begin{figure*}[t]
  \centering
  \includegraphics[width=0.83\linewidth]{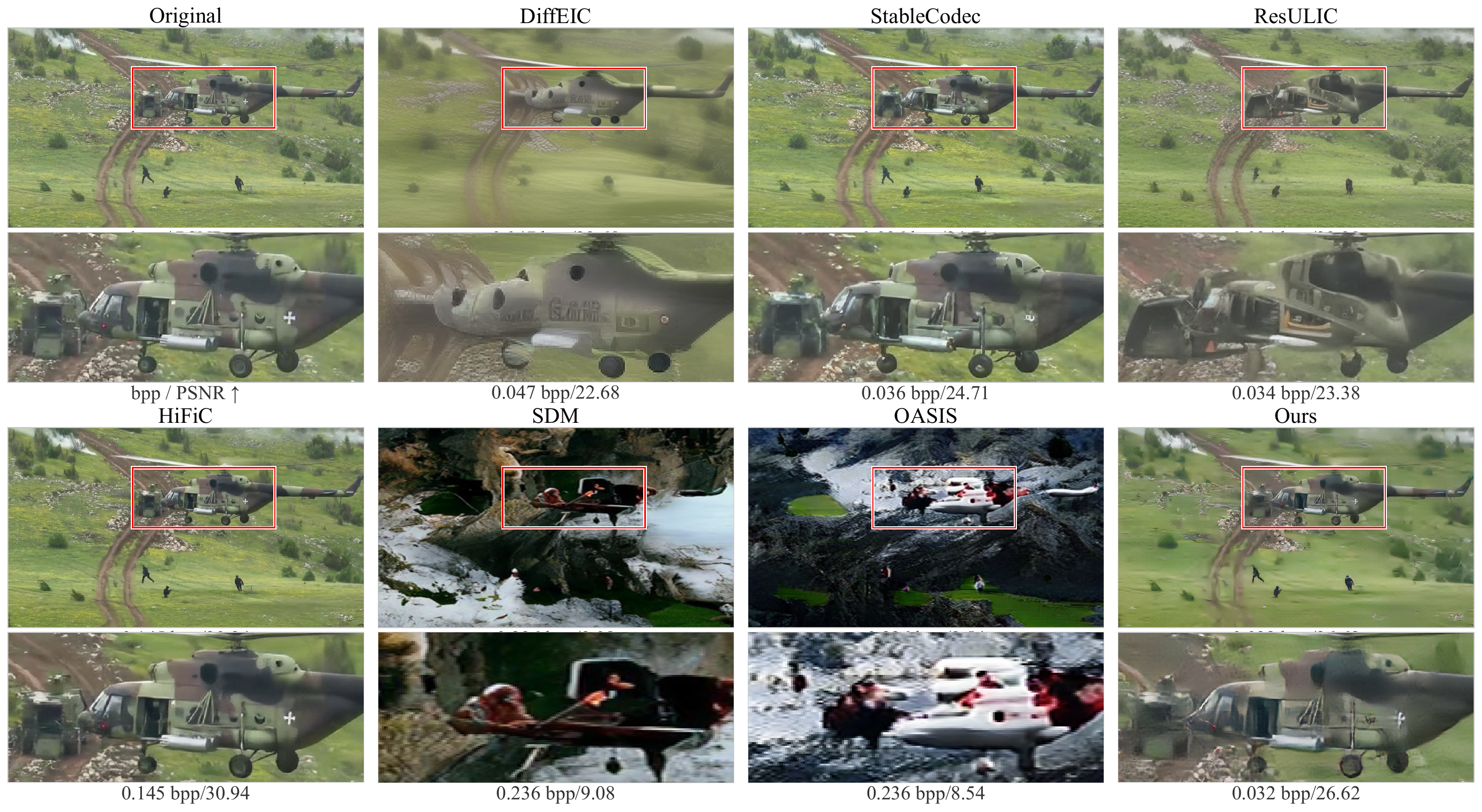}
  \caption{Reconstructions of one aerial image. The lower row enlarges the red box by a factor of two. The bitrate below each reconstruction applies to this image.}
  \label{fig:uav_visual}
\end{figure*}

\noindent\textbf{Visual Comparison at Low Bitrates.} The enlarged crop in Fig.~\ref{fig:uav_visual} shows a difference between edge sharpness and fidelity to the source. Our reconstruction preserves the positions of the outline and opening but blurs their edges. Among the four compression codecs, DiffEIC distorts the scene most severely, letting the figures vanish into the grass, warping the cockpit and fuselage, garbling the markings, and collapsing the cross into a ring. StableCodec preserves the silhouette and keeps the three figures recognizable, but smooths fine texture: panel seams and small fittings lose definition, the white cross fades, and the airframe reads as a soft shape. ResULIC renders sharper detail in places while changing the shape of the marking and opening. The four low-rate reconstructions span only $0.032$--$0.047$~bpp, yet their PSNR decreases from $26.55$~dB for ours to $24.71$, $23.38$, and $22.68$~dB for StableCodec, ResULIC, and DiffEIC, in the same order as the structural damage. At comparable low rates, the codec, not the bitrate, determines which structures survive. The HiFiC example also illustrates why visual comparisons need the accompanying rates. It uses $0.145$~bpp, about $4.5$ times our bitrate on this image, so the two crops represent different bit budgets. SDM and OASIS are the worst, since both alter the scene and lose the helicopter contour at $0.236$~bpp, reaching only $9.08$~dB and $8.54$~dB.

\begin{table}[t]
\centering
\caption{Detection accuracy on 100 COCO validation images. AP retention is the percentage of original-image AP retained after compression. Bold marks the best result among compressed inputs.}
\label{tab:voc}
\footnotesize
\setlength{\tabcolsep}{4pt}
\begin{tabular}{@{}lcccc@{}}
\toprule
Setting & \shortstack{Rate\\(bpp)} & AP $\uparrow$ & AP$_{50}$ $\uparrow$ & \shortstack{AP retention $\uparrow$\\(\%)} \\
\midrule
Original & --- & 0.463 & 0.704 & 100 \\
\midrule
No estimator & 0.0591 & 0.200 & 0.286 & 43.3 \\
$\mathrm{mix}=0$ & 0.0602 & 0.217 & 0.334 & 46.9 \\
$\mathrm{mix}=0.25$ & 0.0632 & 0.206 & 0.297 & 44.5 \\
$\mathrm{mix}=0.5$ & 0.0625 & \textbf{0.239} & \textbf{0.346} & \textbf{51.6} \\
$\mathrm{mix}=0.75$ & 0.0627 & 0.213 & 0.309 & 46.0 \\
$\mathrm{mix}=1$ & 0.0632 & 0.203 & 0.297 & 43.9 \\
\bottomrule
\end{tabular}
\end{table}

\noindent\textbf{Detection After Compression.} Table~\ref{tab:voc} shows that $\mathrm{mix}=0.5$ retains the most detection accuracy among the six compressed settings. At $0.0625$~bpp it reaches $0.239$ AP and $0.346$ AP$_{50}$, compared with $0.200$ and $0.286$ for the baseline without an estimator. Even this setting retains only $51.6\%$ of the $0.463$ AP on original images, so much of the detection gap remains after regional weighting. The gain is smaller against the separately trained uniform model, which reaches $0.217$ AP and $0.334$ AP$_{50}$ at $0.0602$~bpp. Only $\mathrm{mix}=0.5$ exceeds that model on both metrics. With one training run per setting, these results establish the observed ranking but leave the best weighting strength uncertain.

\subsection{Ablation Studies}
\label{sec:exp-e1}
\label{sec:exp-e2}
\label{sec:exp-e5}

\begin{table}[t]
\centering
\caption{Predicted importance and regional quality on 100 COCO images. $\Delta L=\mathrm{LPIPS}_{\mathrm{bg}}-\mathrm{LPIPS}_{\mathrm{tgt}}$ and $\Delta P=\mathrm{PSNR}_{\mathrm{tgt}}-\mathrm{PSNR}_{\mathrm{bg}}$ (dB). Bold marks the lowest LPIPS in each column.}
\label{tab:region}
\footnotesize
\setlength{\tabcolsep}{2pt}
\begin{tabular}{@{}lccccccc@{}}
\toprule
\multirow{2}{*}{Setting} & \multirow{2}{*}{\shortstack{Rate\\(bpp)}} & \multirow{2}{*}{$\rho_{\mathrm{imp}}$} & \multicolumn{3}{c}{LPIPS $\downarrow$} & \multicolumn{2}{c}{Difference} \\
\cmidrule(lr){4-6} \cmidrule(l){7-8}
& & & Full & Target & BG & $\Delta L$ & $\Delta P$ \\
\midrule
No estimator & 0.0591 & --- & 0.2308 & 0.2223 & 0.2286 & $+0.0064$ & $-1.98$ \\
$\mathrm{mix}=0$ & 0.0602 & 1.550 & 0.2489 & 0.2265 & 0.2505 & $+0.0240$ & $-1.86$ \\
$\mathrm{mix}=0.25$ & 0.0632 & 1.563 & \textbf{0.2234} & \textbf{0.2054} & \textbf{0.2246} & $+0.0192$ & $-1.97$ \\
$\mathrm{mix}=0.5$ & 0.0625 & 1.557 & 0.2262 & 0.2080 & 0.2265 & $+0.0185$ & $-1.87$ \\
$\mathrm{mix}=0.75$ & 0.0627 & 1.476 & 0.2351 & 0.2157 & 0.2366 & $+0.0209$ & $-1.73$ \\
$\mathrm{mix}=1$ & 0.0632 & 1.543 & 0.2255 & 0.2072 & 0.2265 & $+0.0193$ & $-1.71$ \\
\bottomrule
\end{tabular}
\end{table}

\noindent\textbf{Regional Quality and Predicted Importance.} Table~\ref{tab:region} shows that box supervision gives the target regions higher predicted importance across all five settings. The target-to-background ratio of mean predicted importance, $\rho_{\mathrm{imp}}$, is $1.476$ to $1.563$ across the five models, including the uniform setting ($\mathrm{mix}=0$), where the estimator still receives box supervision. The largest target LPIPS reduction occurs at $\mathrm{mix}=0.25$. Relative to the baseline without an estimator, target LPIPS falls from $0.2223$ to $0.2054$ ($7.6\%$), while background LPIPS falls from $0.2286$ to $0.2246$ ($1.7\%$). The larger target gain is consistent with a loss that weights errors inside the boxes more heavily. The mean rate also rises by $6.9\%$, from $0.0591$ to $0.0632$~bpp, so this comparison includes a change in the total bit budget.

\begin{figure*}[t]
  \centering
  \includegraphics[width=0.83\linewidth]{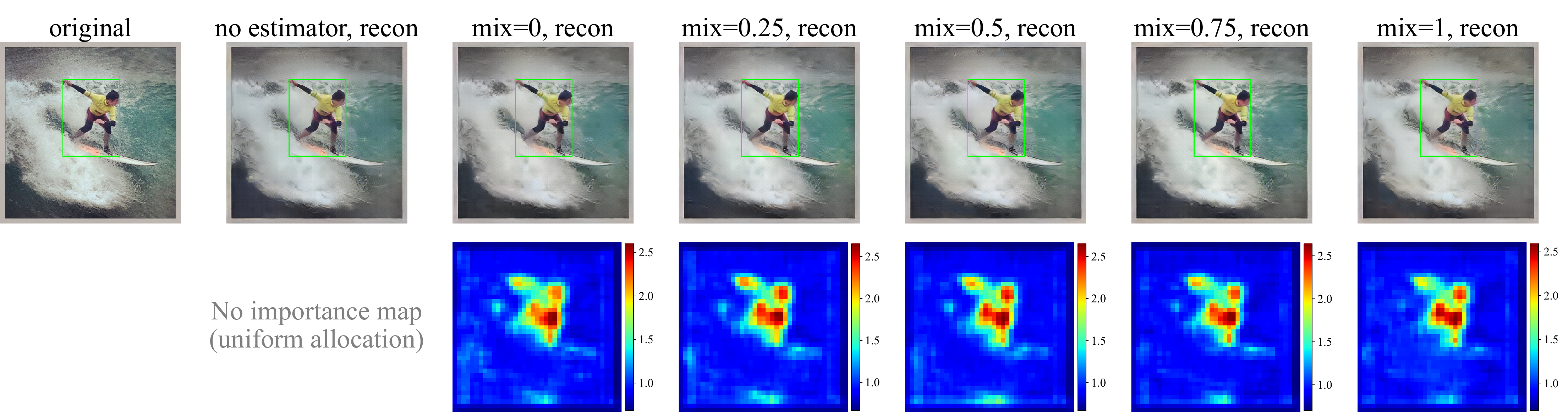}
  \caption{Reconstructions (top) and predicted importance maps (bottom) for one COCO image. Green boxes mark the annotated objects. Red and blue indicate higher and lower predicted importance, respectively.}
  \label{fig:importance_viz}
\end{figure*}

\noindent\textbf{Spatial Patterns in the Importance Maps.} In Fig.~\ref{fig:importance_viz}, the strongest responses stay in similar locations as $\mathrm{mix}$ varies from $0$ to $1$. All five estimators learn from the same type of box annotation, which helps explain why changing the weight in the codec loss has little visible effect on the locations of the peaks in this example. The uniform model also produces a map, while the baseline without an estimator produces none. At $\mathrm{mix}=0$ the branch still predicts importance, although every pixel receives the same distortion weight. The heatmaps therefore visualize the estimator's output and cannot quantify the bits spent on individual regions.

\begin{table}[t]
\centering
\caption{Full-image reconstruction quality and bitrate on 100 COCO validation images. Each row represents a separate training run. Bold marks the best quality score in each column.}
\label{tab:rate_distortion}
\footnotesize
\setlength{\tabcolsep}{4pt}
\begin{tabular}{@{}lcccc@{}}
\toprule
Setting & \shortstack{Rate\\(bpp)} & \shortstack{PSNR $\uparrow$\\(dB)} & MS-SSIM $\uparrow$ & LPIPS $\downarrow$ \\
\midrule
No estimator & 0.0591 & 22.97 & 0.856 & 0.2308 \\
\midrule
$\mathrm{mix}=0$ & 0.0602 & \textbf{23.21} & \textbf{0.862} & 0.2489 \\
$\mathrm{mix}=0.25$ & 0.0632 & 23.05 & 0.860 & \textbf{0.2234} \\
$\mathrm{mix}=0.5$ & 0.0625 & 23.09 & 0.858 & 0.2262 \\
$\mathrm{mix}=0.75$ & 0.0627 & 22.98 & 0.854 & 0.2351 \\
$\mathrm{mix}=1$ & 0.0632 & 23.12 & 0.857 & 0.2255 \\
\bottomrule
\end{tabular}
\end{table}

\noindent\textbf{Effect of Weighting on Full-Image Quality.} In Table~\ref{tab:rate_distortion}, uniform weighting gives the highest PSNR ($23.21$~dB) and MS-SSIM ($0.862$), but also the highest LPIPS ($0.2489$). At $\mathrm{mix}=0.25$, LPIPS falls to $0.2234$ and improves on 94 of 100 images relative to uniform weighting (paired $p=1.3\times10^{-21}$). The mean rate rises by $5.0\%$ and PSNR falls to $23.05$~dB. The effect is not monotonic. Increasing $\mathrm{mix}$ to $0.75$ raises LPIPS to $0.2351$, above the no-estimator baseline of $0.2308$. Regional weighting changes which pixel errors the model penalizes, while full-image LPIPS also includes changes outside the boxes.

\begin{table*}[t]
\centering
\caption{Reconstruction over a simulated 16-QAM AWGN channel on 30 COCO images with three channel seeds per image at each SNR ($E_b/N_0$, dB). Loss is the fraction of undecodable image transmissions. A dagger ($\dagger$) marks PSNR values (dB) averaged only over successful reconstructions. A dash denotes an unavailable value.}
\label{tab:e6}
\footnotesize
\setlength{\tabcolsep}{4pt}
\begin{tabular}{@{}lcccccccc@{}}
\toprule
\multirow{2}{*}{SNR (dB)} & \multicolumn{2}{c}{Bare link} & \multicolumn{2}{c}{Uniform $t=7$} & \multicolumn{2}{c}{Uniform $t=10$} & \multicolumn{2}{c}{Hyperprior-priority (proposed)} \\
\cmidrule(lr){2-3} \cmidrule(lr){4-5} \cmidrule(lr){6-7} \cmidrule(lr){8-9}
& PSNR $\uparrow$ & Loss $\downarrow$ & PSNR $\uparrow$ & Loss $\downarrow$ & PSNR $\uparrow$ & Loss $\downarrow$ & PSNR $\uparrow$ & Loss $\downarrow$ \\
\midrule
$3$  & --- & $1.00$ & --- & $1.00$ & $25.56\smash{^{\dagger}}$ & $0.944$ & $24.80\smash{^{\dagger}}$ & $0.944$ \\
$6$  & --- & $1.00$ & $23.48\smash{^{\dagger}}$ & $0.078$ & $23.93$ & $0.00$ & $23.20$ & $0.00$ \\
$9$  & $20.76\smash{^{\dagger}}$ & $0.900$ & $23.95$ & $0.00$ & $23.95$ & $0.00$ & $23.95$ & $0.00$ \\
$10$ & $21.71\smash{^{\dagger}}$ & $0.600$ & $23.95$ & $0.00$ & $23.95$ & $0.00$ & $23.95$ & $0.00$ \\
$12$ & $23.61\smash{^{\dagger}}$ & $0.056$ & $23.95$ & $0.00$ & $23.95$ & $0.00$ & $23.95$ & $0.00$ \\
$15$ & $23.95$ & $0.00$ & $23.95$ & $0.00$ & $23.95$ & $0.00$ & $23.95$ & $0.00$ \\
\midrule
\multicolumn{9}{l}{\textbf{Block loss at $6$~dB} (16 blocks per image)} \\
Block loss rate & \multicolumn{2}{c}{---} & \multicolumn{2}{c}{$7.2\%$} & \multicolumn{2}{c}{$0.07\%$} & \multicolumn{2}{c}{$7.1\%$} \\
\midrule
\multicolumn{9}{l}{\textbf{Transmitted rate at zero observed image loss}} \\
Rate (bpp) & \multicolumn{2}{c}{$0.0744$} & \multicolumn{2}{c}{$0.1285$} & \multicolumn{2}{c}{$0.1748$} & \multicolumn{2}{c}{$0.1338$} \\
Relative to payload & \multicolumn{2}{c}{$1.00\times$} & \multicolumn{2}{c}{$1.73\times$} & \multicolumn{2}{c}{$2.35\times$} & \multicolumn{2}{c}{$1.80\times$} \\
\midrule
\multicolumn{9}{l}{\textbf{Comparison with uniform $t=10$ at $6$~dB}} \\
Bitrate change & \multicolumn{2}{c}{---} & \multicolumn{2}{c}{---} & \multicolumn{2}{c}{reference} & \multicolumn{2}{c}{{\boldmath$-23.5\%$}} \\
Image loss rate & \multicolumn{2}{c}{---} & \multicolumn{2}{c}{worse} & \multicolumn{2}{c}{reference} & \multicolumn{2}{c}{same} \\
\bottomrule
\end{tabular}
\end{table*}

\noindent\textbf{Channel Protection and Transmitted Rate.} At $15$~dB, all schemes in Table~\ref{tab:e6} reach $23.95$~dB PSNR and $0.888$ MS-SSIM with an unprotected payload of $0.0744$~bpp. At lower SNRs, conditional PSNR may average over different surviving images across schemes. Two schemes have zero observed whole-image losses at $6$~dB but require different rates. Hyperprior-priority protection transmits $0.1338$~bpp, $23.5\%$ less than the $0.1748$~bpp of uniform strong protection, because the spatial packets carry less redundancy. The difference appears in the quality of the decoded images. Block loss rises from $0.07\%$ to $7.1\%$ and mean PSNR falls from $23.93$ to $23.20$~dB. The hyperprior can remain decodable even when some spatial blocks are lost. Uniform $t=7$ reduces the rate further to $0.1285$~bpp, but $7.8\%$ of image transmissions then fail at the same SNR.

\subsection{Further Analysis}
\label{sec:discussion}
\label{sec:exp-complexity}
\label{sec:stats}

\begin{figure*}[t]
  \centering
  \includegraphics[width=0.73\linewidth]{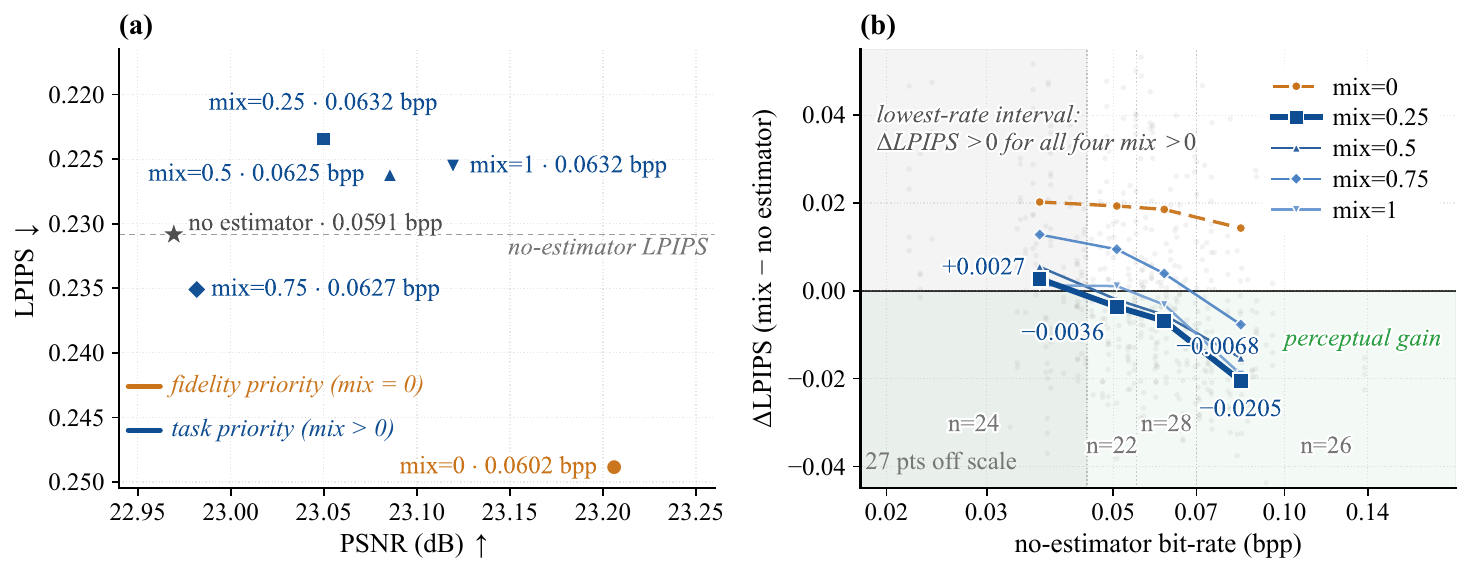}
  \caption{Image quality and bitrate for the five $\mathrm{mix}$ settings. (a) PSNR and LPIPS at each operating point. Amber denotes $\mathrm{mix}=0$, blue denotes $\mathrm{mix}>0$, and the grey star denotes the variant without importance weighting. Marker shapes distinguish the settings. Labels give the group-mean bitrate. (b) Per-image LPIPS difference relative to the no-estimator baseline, plotted against the baseline bitrate on a log scale. Negative values (green) indicate an improvement. The four bitrate intervals are $<0.045$, $0.045$ to $0.055$, $0.055$ to $0.07$, and $\ge0.07$~bpp, with $n=24/22/28/26$ images, respectively. The plot shows the mean for each interval. A further $27$ points fall outside the plotted range.}
  \label{fig:tradeoff}
\end{figure*}

\noindent\textbf{Per-Image Quality Across Bitrate Intervals.} Fig.~\ref{fig:tradeoff} shows that the mean LPIPS gain at $\mathrm{mix}=0.25$ is unevenly distributed. Across all 100 images, 72 improve relative to the no-estimator baseline (paired $p=8.4\times10^{-4}$). Grouping images by their baseline rate reveals a reversal. From the lowest to the highest interval, the mean LPIPS difference is $+0.0027$, $-0.0036$, $-0.0068$, and $-0.0205$, where a negative value favors the weighted model. All four positive weights have higher mean LPIPS in the lowest interval, which contains 24 images. The overall mean pools those images with the 76 in the three higher intervals. Each interval contains different images, so the plot describes variation across images at their observed rates.

\begin{figure*}[t]
\centering
\includegraphics[width=0.73\linewidth]{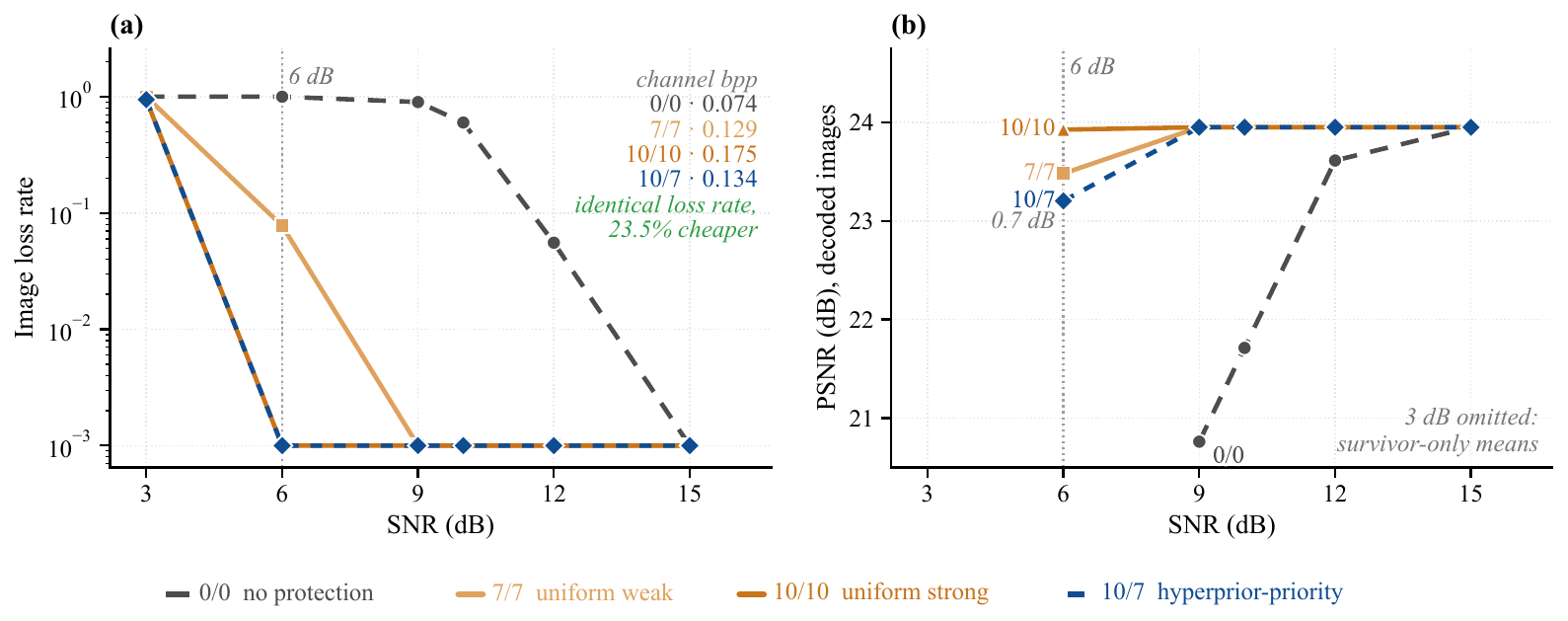}
\caption{Image loss and reconstruction PSNR across SNRs for 30 images and three channel seeds. Zero observed losses are plotted at $10^{-3}$ on the logarithmic axis. PSNR is averaged over decodable transmissions. Labels give transmitted rates.}
\label{fig:e6}
\end{figure*}

\noindent\textbf{Image Loss and Quality Across SNRs.} Fig.~\ref{fig:e6} shows a sharp change in whole-image loss between the two lowest tested SNRs. Uniform strong protection and hyperprior-priority protection both lose $94.4\%$ of image transmissions at $3$~dB and none at $6$~dB. The unprotected link first reaches zero observed loss at $15$~dB. Among images that can be decoded, a second pattern emerges. At $6$~dB, the two strong schemes differ by $0.73$~dB in mean PSNR because a decodable image can still contain missing blocks. At $9$~dB and above, all protected schemes reach the clean reference of $23.95$~dB on this sample.

\begin{table}[t]
\centering
\caption{Encoder and decoder complexity, including entropy modeling. Parameters are in millions (M) and MACs in thousands per pixel (K/px). Bold marks the lowest parameter counts and the lowest decoder MAC count.}
\label{tab:payload}
\footnotesize
\setlength{\tabcolsep}{2.5pt}
\begin{tabular}{@{}lcccc@{}}
\toprule
\multirow{2}{*}{Method} & \multicolumn{2}{c}{Encoder} & \multicolumn{2}{c}{Decoder} \\
\cmidrule(lr){2-3} \cmidrule(lr){4-5}
& \shortstack{Params. $\downarrow$\\(M)} & \shortstack{MACs $\downarrow$\\(K/px)} & \shortstack{Params. $\downarrow$\\(M)} & \shortstack{MACs $\downarrow$\\(K/px)} \\
\midrule
DLF~\cite{DLF_ICCV2025} & 437.35 & 1915.35 & 561.63 & 4160.99 \\
StableCodec~\cite{StableCodec_ICCV2025} & 102.23 & 2537.51 & 985.27 & 6201.66 \\
AEIC-ME~\cite{AEIC_CVPR2026} & 55.91 & 204.26 & 951.47 & 2884.88 \\
HiFiC~\cite{HiFiC_2020} & \textbf{24.69} & 97.84 & 168.28 & 675.45 \\
ResULIC~\cite{ULGIC_2024} & 46.01 & 2140.08 & 1334.99 & 14585.58 \\
Ours & 24.84 & 97.8 & \textbf{68.72} & \textbf{286.60} \\
\bottomrule
\end{tabular}
\end{table}

\noindent\textbf{Encoder and Decoder Complexity.} Table~\ref{tab:payload} shows that the deployed encoder has a similar cost to HiFiC. It uses $24.84$\,M parameters and $97.8$\,K MACs per pixel, compared with $24.69$\,M and $97.84$\,K for HiFiC. The two encoder MAC counts are reported at different precision. The importance estimator contributes $0.558$\,M parameters during training and is removed at inference, leaving an encoding cost of $6.42$~GMACs per $256\times256$ image. The difference is larger at the decoder. Our decoder uses $68.72$\,M parameters and $286.60$\,K MACs per pixel, compared with $168.28$\,M and $675.45$\,K for HiFiC. Of our decoder parameters, $57.2$\,M belong to the reconstruction network and $11.5$\,M to hyperprior synthesis. On the same body-only basis, EGIC reports $156.8$\,M parameters.

\noindent\textbf{Training Variation and Statistical Scope.} The small differences among positive weights are sensitive to which images enter the comparison. At $\mathrm{mix}=0.25$, mean LPIPS is $0.0028$ lower than at $0.5$ (paired $p=0.004$), but excluding the five most outlying images raises $p$ to $0.06$. The comparison between $0.5$ and $1$ gives $p=0.51$. Training variation poses a separate limitation. The uniform model and the baseline without an estimator differ by $7.8\%$ in full-image LPIPS despite using the same distortion objective. Each setting was trained once, and the unadjusted paired tests quantify variation across images. We therefore use $\mathrm{mix}=0.5$ as a representative setting.

\noindent\textbf{Scope of the Evaluation.} The source and channel evaluations count different bits. On the 30 resized images, the packetized payload rate is approximately $1.058\,q_{\mathrm{bpp}}+0.022$~bpp ($R^2=0.97$), reflecting independent coding of spatial blocks, integrity checks, and container overhead. The source experiment reports one entropy estimate for the complete image, so the regional distortion measurements do not identify how many bits each box receives. The channel results cover three noise draws per image under AWGN. Measurements under fading and on a physical link would be needed to assess transmission performance, latency, and power under deployment conditions.

\let\subsection\IEEEstandardSubsection

\FloatBarrier
\section{Conclusion}
\label{sec:conclusion}

We presented a semantic image codec that learns regional distortion weights from bounding boxes during training. The deployed encoder runs in one pass without a detector or importance estimator, and the receiver reconstructs each bitstream deterministically. On COCO, task weighting lowers target-region LPIPS and raises AP retention from $43.3\%$ to $51.6\%$ at $\mathrm{mix}=0.5$. Relative to the separately trained $\mathrm{mix}=0$ model, LPIPS improves in both target and background regions, and single runs do not establish an optimal weighting strength. On 30 UAV images, our codec exceeds ResULIC by $2.72$~dB in PSNR at $0.021$~bpp and matches HiFiC in MS-SSIM at about $66\%$ lower bitrate, with $10\%$ to $12\%$ higher full-image LPIPS. In channel simulations, stronger protection for the hyperprior yields zero observed image losses at tested SNRs of $6$~dB and above while using $23.5\%$ fewer bits than uniform strong protection.

\bibliographystyle{IEEEtran}
\bibliography{lasc_sc_en}

\end{document}